\documentclass[10pt,journal,letterpaper]{IEEEtran}
\usepackage[T1]{fontenc}
\usepackage[utf8]{inputenc}
\usepackage{microtype,graphicx,booktabs,tabularx,array,listings,placeins}
\usepackage[hidelinks]{hyperref}
\hypersetup{pdftitle={Deep Learning Transfer and Multimodal Evidence for Sonar UXO Classification},pdfauthor={Winston E. Anthony, Ted Fujimoto, Tom Grimes}}
\title{Deep Learning Transfer and Multimodal Evidence for Sonar UXO Classification}
\author{Winston~E.~Anthony\textsuperscript{1}, Ted~Fujimoto\textsuperscript{2}, Tom~Grimes\textsuperscript{2}\\[6pt]
\small\textsuperscript{1}Integrated Discovery Sciences Directorate, Pacific Northwest National Laboratory, Richland, WA 99354\\
\small\textsuperscript{2}National Security Directorate, Pacific Northwest National Laboratory, Richland, WA 99354}
\begin{document}
\maketitle

\begin{abstract}
Sonar classification of unexploded ordnance (UXO) requires discrimination between hazardous targets and visually similar clutter under variable viewing conditions. Pretrained deep-learning representations were evaluated for transfer to sonar, together with additional looks and alternative forms of language-model evidence. The development archive contained 1,001 chips from 138 groups. Field evaluation used 316 chips from 41 explicitly typed contacts in the Sequim Bay 2023 survey, including 32 ordnance-containing and nine clutter contacts. With the CLIP visual encoder held fixed, a supervised readout achieved contact-level ROC-AUC 0.882; image-text similarity achieved 0.778. On a fixed 36-contact subset, expected AUC increased from 0.696 with one look to 0.831 with six; five looks retained AUC 0.819. Astra/N4 achieved the highest original direct-LLM AUC, 0.684, among 28 configurations. Across three unchanged image-only runs, substantially more repeatable discrimination was obtained from its debris-observation score than from direct class probabilities: mean AUCs were 0.774 and 0.513, with sample standard deviations of 0.033 and 0.150, respectively. The debris-score direction had been fixed on development data, and contact ordering was also retained across runs. Tutor-student criteria, numerical descriptors, and classifier-assisted dossiers were examined as complementary ways of connecting evidence to decisions. At a budget of 15 investigations, 14 ordnance-containing contacts were recovered by the debris ranking in every run, compared with 15 for frozen CLIP. These findings supported separating structured observation extraction from class-decision modeling and evaluating both discrimination and repeatability in sonar investigation workflows.

\end{abstract}
\section{Introduction}
Underwater munitions pose safety and environmental concerns for activities on and above the seabed [1]. Their investigation requires a sequence of decisions, from detecting a candidate return to identifying the object and determining an appropriate response. Sonar automatic target recognition has therefore been studied as a means of supporting UXO remediation and reducing the workload of reviewing acoustic imagery [2], [3]. Within this sequence, classification has a specific role: determining which detected contacts are more likely to contain ordnance than benign clutter.

That distinction is difficult to make from appearance alone. A munition may rest on the seafloor, lie partly within sediment, or present an oblique aspect to the sonar. Highlight and shadow structure vary with acquisition geometry, and metal clutter can exhibit compact shapes and strong returns similar to those of ordnance. A classifier must extract features that remain useful across this variability. The problem also involves limited labeled data. Published studies have addressed this constraint through simulation, transfer learning, and complementary learning from sonar examples [4], [5]. These approaches motivate direct evaluation of how pretrained representations behave on recorded survey data.

Deep learning offers several ways to transfer prior visual experience. Convolutional neural networks (CNNs) learn hierarchical image features, while vision-language models such as CLIP learn relationships between images and text [6], [7]. Their representations can be used without encoder adaptation, fitted with a small supervised classifier, or fine-tuned on the target domain. Each approach imposes a different requirement on labeled sonar data. The first question in this study was how these approaches compared for UXO-versus-clutter classification across a development archive and a field survey.

The second question concerned the amount of evidence collected for each contact. Repeated looks provide different observations of the same target, allowing information to be combined across views. Multiview recognition has exploited this principle in other visual domains [8]. For sonar investigation, the relevant question is both statistical and practical: how much does classification improve with additional looks, and how much discrimination can be retained with fewer looks?

Language models provide another means of combining evidence. Alongside image inputs, numerical measurements and textual criteria can be supplied for comparison and interpretation. Multimodal learning distinguishes representation, alignment, and fusion as related problems [9], and language-model studies have examined reasoning over text and visual evidence [10], [11]. These capabilities motivated the third question: which forms of evidence support sonar classification by LLMs, and how consistently are they translated into contact scores? Direct class probabilities and structured observation fields were compared across repeated image requests. Transferred written criteria, fitted observation readouts, and numerical dossiers were then examined as complementary ways of connecting evidence to decisions.

The fourth question linked classification to the domain decision. Contact scores were translated into ranked dig lists and evaluated by ordnance recovery and clutter-investigation effort, including variation across repeated LLM runs. The study was organized around the hypothesis that pretrained visual representations would support sonar classification and that complementary looks and structured evidence would enrich contact interpretation. Together, the four analyses connected representation transfer, the number of looks, the composition and repeatability of decision evidence, and the resulting investigation priorities. The contribution was an empirical comparison on a common field cohort, including 28 retained direct-LLM configurations, paired class-score and observation-score reliability assessments, and numerical/textual evidence regimes evaluated with their original procedures.

\section{Related Work}
\subsection{Sonar Recognition and Representation Transfer}
Sonar target recognition has an established literature spanning image processing, engineered features, machine learning, and deep learning. Isaacs examined automatic recognition for underwater UXO remediation [2], while Hozyn reviewed detection and classification methods for mine-like objects in sonar imagery [3]. These studies place classification within a wider detection, identification, and disposal workflow. They also motivate evaluation using the kinds of clutter and observation conditions encountered in the intended application.

Transfer learning and training-data construction have been explored specifically for acoustic imagery. Sciegienka and Blachnik developed a simulated forward-looking sonar dataset containing 69,444 UXO and non-UXO images and evaluated several pretrained architectures [4]. Hwang and colleagues investigated complementary learning for active target classification with limited sonar data [5]. These contributions establish the importance of data availability and adaptation. The present study focused on recorded contact chips, transfer to the 2023 field cohort, and the evidence available when each contact was classified.

Residual networks provided an image-recognition baseline [6]. CLIP supplied a different pretraining objective: matching images and natural-language descriptions across a large collection of internet image-text pairs [7]. Its visual features and its image-text similarity scores offered two distinct transfer mechanisms. Both were evaluated here, together with supervised readouts and late-layer fine-tuning, to separate encoder adaptation from downstream classification.

\subsection{Multiple Views and Multimodal Evidence}
Multiple observations can reveal complementary aspects of an object. Multiview CNNs demonstrated the utility of pooling view-dependent representations for shape recognition [8]. The sonar analysis in this study evaluated the same general principle through contact-level score aggregation and fixed look budgets. Recorded looks, rather than rendered camera poses or inferred sonar angles, defined the available observations.

Combining image, numerical, and textual information introduces a related evidence-design problem. The taxonomy of multimodal learning distinguishes the representation of each input from the mechanism used to combine inputs [9]. In the present experiments, numerical descriptors were derived from sonar chips and expressed alongside textual criteria. They supplied an alternative representation of the image evidence, rather than an independent physical sensor measurement.

Language-model research has demonstrated reasoning over arithmetic, symbolic, and commonsense tasks [10], and multimodal reasoning has been studied by separating rationale generation from answer inference [11]. This literature motivated the use of LLMs as interpreters of sonar evidence. The evaluated procedures used structured class scores, short evidence descriptions, and externally computed numerical inputs. Tutor-student instruction additionally transferred criteria learned from labeled development examples. Their performance was assessed through the resulting contact scores.

\section{Data and Evaluation}
\subsection{Sonar Contacts and Labels}
The development archive, labeled 2020-2022, contained 1,001 grayscale sonar chips from 138 recorded groups: 77 ordnance and 61 clutter. A chip was an individual acoustic image. A contact was the evaluation unit to which one or more chips were assigned. A look referred to one recorded chip for that contact. Groups were kept intact during development evaluation, so different views of the same recorded group did not cross a training/test fold boundary.

The field data were obtained from the Sequim Bay 2023 survey. Of 55 supplied contacts, 41 had explicit source types and were included in the primary analysis. These contacts contributed 316 chips and comprised 32 ordnance-containing and nine clutter contacts. A contact containing both ordnance and clutter was labeled positive. The clutter set included a chain, a grapnel anchor, two monuments, a propeller, a SCUBA tank, two scrap-metal contacts, and a wheel. Two contacts had unknown source types, and 12 lacked matching truth records; their labels remained unknown. Table I summarizes the populations.

\begin{table*}[!t]\caption{Data populations. Counts refer to recorded groups or contacts; positive contacts could contain more than one physical item. The structured-readout development subset was used only for the fitted LLM observation models.}
\centering\fontsize{8}{9.5}\selectfont\begin{tabularx}{\textwidth}{@{}>{\hsize=2.2\hsize\linewidth=\hsize\raggedright\arraybackslash}X >{\hsize=0.65\hsize\linewidth=\hsize\raggedright\arraybackslash}X >{\hsize=0.65\hsize\linewidth=\hsize\raggedright\arraybackslash}X >{\hsize=0.75\hsize\linewidth=\hsize\raggedright\arraybackslash}X >{\hsize=0.75\hsize\linewidth=\hsize\raggedright\arraybackslash}X@{}}\toprule
Population & Contacts & UXO & Clutter & Chips\\\midrule
Development (2020-2022 archive) & 138 & 77 & 61 & 1,001\\
Field (Sequim Bay 2023) & 41 & 32 & 9 & 316\\
Field inputs without explicit labels & 14 & Unknown & Unknown & 74\\
Structured-readout development subset & 108 & 63 & 45 & 432\\
\bottomrule\end{tabularx}\end{table*}
Field labels were joined to contact records using the supplied coordinate correspondence and explicit object types. Development labels were checked against the source categorical codes. Exact pixel duplication was screened across the supplied chips. Illustrative recorded views are shown in Fig. 1; physical orientation and burial state were not assigned from these images.

\begin{figure*}[!t]\centering\includegraphics[width=\textwidth]{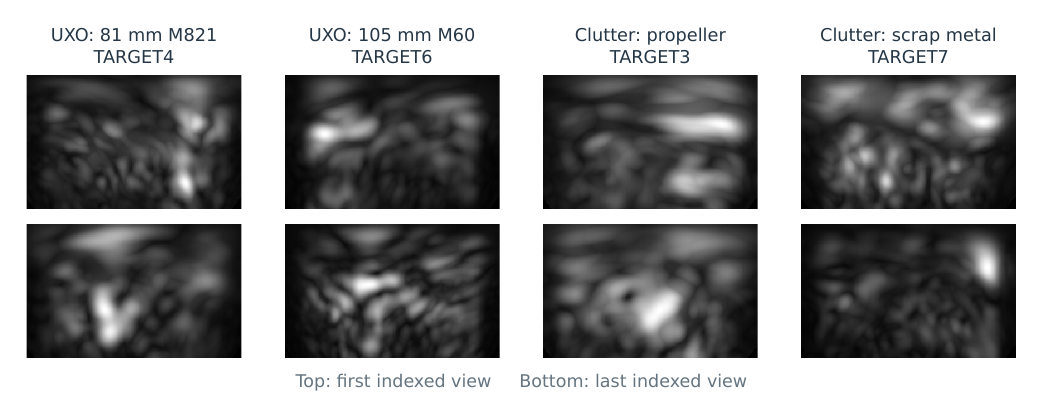}
\caption{Recorded sonar views of UXO and metal clutter. The first and last indexed chips were shown for each contact with a common grayscale display range. The paired observations illustrated appearance variability within contacts.}\end{figure*}
\subsection{Study Design}
The analysis followed the four research questions in sequence (Fig. 2). Visual classifiers were fitted on development data and evaluated on the field cohort. Look-count experiments used fixed subsets defined by the number of available views. Language-model configurations were evaluated with their specified image, numerical, and textual inputs. Finally, contact rankings were translated into investigation budgets.

Primary field comparisons used the same 41 contacts. Original trained fits, prompts, response scores, view-selection procedures, and pooling rules were preserved. Development-only results were reported separately. The exact-look experiments retained their availability-defined subsets, and the fitted structured-observation readouts retained four views per contact, or three for the wheel contact. The evaluation was retrospective: the field cohort had been inspected during earlier analyses. Model selection and field-informed exploratory procedures were identified in the corresponding methods.

\begin{figure*}[!t]\centering\includegraphics[width=\textwidth]{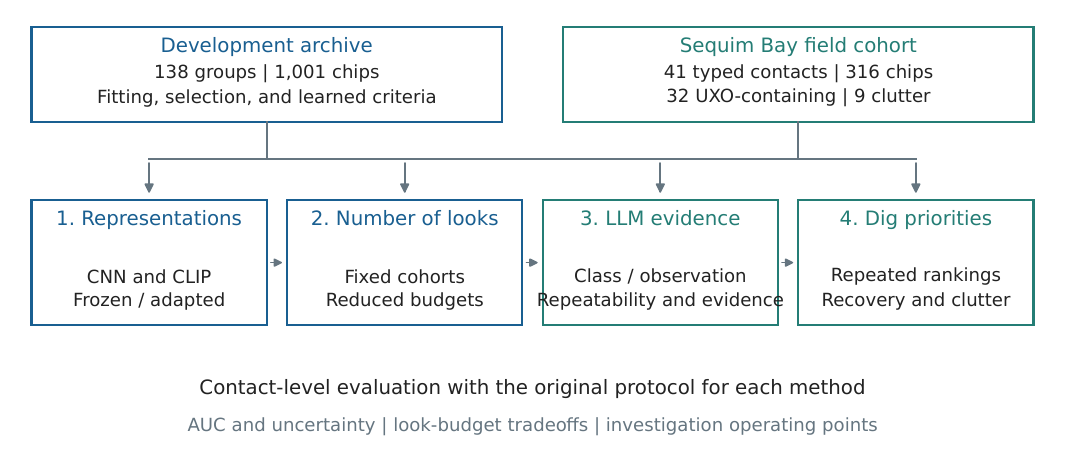}
\caption{Study design. Development data supplied supervised fitting, prompt selection, and learned criteria. The field comparisons shared contact labels while retaining each method's evidence and aggregation protocol. Look-budget analyses used fixed availability-defined subsets.}\end{figure*}
\subsection{Statistical and Domain Metrics}
Ranking was measured using contact-level ROC-AUC [12]. Each contact received equal evaluation weight, regardless of its number of views. An AUC of 0.5 indicated chance ranking; higher values indicated greater separation of positive and clutter contacts. Field confidence intervals were obtained from 10,000 class-stratified contact-bootstrap draws. The same resampled contact indices were used within paired comparisons. For the common-cohort analyses, the random seed was 20260918. These intervals described sampling variation conditional on the evaluated score vectors.

A separate Astra/N4 reliability assessment was performed across three complete image-only runs on the identical field data. Request bodies, image bytes, output limits, the original probability parser, and mean-log-odds pooling were held fixed. Debris-observation AUC was assessed separately from the same responses, using the original all-view arithmetic mean and development-fixed positive direction. For each output, the mean of the three run AUCs and their sample standard deviation were reported. The 95\% interval for the mean was calculated using Student's t distribution with two degrees of freedom: mean plus or minus 4.303 times the standard deviation divided by the square root of three. These intervals described run-to-run variability on fixed data and were distinguished from contact-bootstrap uncertainty. Pairwise Spearman correlations were calculated between matched contact scores, with average ranks assigned to ties. The original panel results were retained independently of the reliability summaries.

Threshold-based classification was summarized by object accuracy, sensitivity, specificity, and balanced accuracy. Thresholds were either the specified default or a value selected from development predictions and then transferred unchanged. Accuracy was interpreted alongside class balance: the field cohort contained 32 positives among 41 contacts, corresponding to 78.0\% accuracy for an always-positive decision. The dig analysis used the number of contacts selected, ordnance-containing contacts recovered, and clutter contacts selected. The frozen-CLIP reference and both Astra outputs were compared at the same investigation and clutter budgets, with each Astra run retained separately. At a fixed investigation count, expected recovery was averaged over permutations within exact-score ties. Clutter-budget summaries included or excluded complete tied-score groups, preserving attainable score thresholds. These were retrospective operating summaries conditional on the supplied candidate contacts; observed ranges across runs were not confidence intervals.

\section{Methods}
\subsection{Transfer of Visual Representations}
ResNet-18 and CLIP ViT-B/32 were evaluated as pretrained visual backbones. CLIP supervised readouts used the 768-dimensional pooled vision-tower output before multimodal projection. Grayscale values were replicated across three channels and resized bilinearly to 224 by 224 pixels. ResNet-18 received native-size images with ImageNet normalization. Identity image inputs were used for the main classifier comparison, without test-time augmentation.

For frozen CLIP, a neural probe and regularized logistic readouts were fitted. Logistic variants used 64 principal components of raw, L2-normalized, or within-vector standardized features. The standardized variant centered each image's feature vector by its coordinate mean and scaled its Euclidean norm to the square root of 768. PCA was fitted by full singular-value decomposition. Regularization was selected from nine inverse-penalty values between 0.0001 and 10,000 using three inner grouped folds. Five outer grouped folds supplied development out-of-fold (OOF) predictions. PCA and classifier selection used only the respective training partitions. Chip probabilities were averaged to produce contact scores.

The neural probe consisted of layer normalization, dropout, and a linear classification head. Fine-tuning adapted the final CLIP transformer block or the final ResNet stage along with the classification head. Neural models were optimized with class-weighted binary cross-entropy and AdamW. Inner group holdouts selected training duration under a 30-epoch cap per stage. Models were then reinitialized and fitted to the full outer-training partition; final field models used all development chips. A historical four-seed frozen-CLIP probe ensemble was also evaluated from its saved mean probabilities. Its original training procedure was retained.

Image-text similarity used the CLIP projection space with both encoders held fixed. Differences between the image similarities to two descriptions were computed per chip, signed according to the development-selected direction, and averaged within contacts. The description pair and direction were selected from 44 candidate pairs using development labels. The selection procedure and the supervised readouts were distinct forms of adaptation. Table II summarizes the information used by the experimental families.

\begin{table*}[!t]\caption{Evidence and adaptation by method family. Numerical measurements were derived from the recorded sonar images. Classifier assistance was supplied only in the conditions identified in the table and the result labels.}
\centering\fontsize{8}{9.5}\selectfont\begin{tabularx}{\textwidth}{@{}>{\hsize=0.88\hsize\linewidth=\hsize\raggedright\arraybackslash}X >{\hsize=1.16\hsize\linewidth=\hsize\raggedright\arraybackslash}X >{\hsize=1.08\hsize\linewidth=\hsize\raggedright\arraybackslash}X >{\hsize=0.88\hsize\linewidth=\hsize\raggedright\arraybackslash}X@{}}\toprule
Method family & Evidence at evaluation & Learned/adapted component & Contact score\\\midrule
CNN / CLIP readout & Sonar chips & Supervised readout or late encoder layers & Mean chip probability\\
CLIP image-text & Chips and two descriptions & Development-selected descriptions/sign & Mean signed similarity difference\\
Direct LLM & Individual chips and task prompt & No weight updates & Selected view or mean log odds\\
Tutor-student & Chips, criteria, measurements; optional classifier score & Written criteria from labeled development examples & Mean chip probability\\
Structured LLM observations & Chips and N4 observation schema & Observation mean or fitted logistic readout & All-view cue mean or up to four views\\
Text dossier & Numerical descriptions; optional classifier evidence & Fixed evidence-specific prompt & Mean of five judgments\\
Matched LLM inputs & All-view sheet, measurements, or both & Common UXO/clutter prompt & Mean of three judgments\\
\bottomrule\end{tabularx}\end{table*}
\subsection{Number of Looks}
The standardized frozen-CLIP/PCA/logistic classifier was used for view-budget analysis. For each maximum budget K of four, six, or eight looks, contacts with at least K available views formed a fixed cohort. Exactly k distinct looks per contact were sampled for each value from one to K. Chip probabilities were averaged within contacts, and expected AUC was estimated over 4,096 view allocations. Contact resampling was performed after averaging over allocations to estimate uncertainty in expected performance.

Development-selected budgets were the smallest look counts retaining at least 95\% of the above-chance discrimination obtained with K looks. Those counts were then evaluated on the corresponding fixed field cohorts. A 0.05 AUC-loss tolerance was also examined using the original multiplicity-adjusted one-sided bounds. This analysis characterized the value of the recorded observations and the discrimination retained under a reduced look budget.

\subsection{Direct Language-Model Judgments}
A retained panel of 28 zero-shot model-prompt configurations was drawn from the archived development inventory. Six prompts (N0-N4 and R0) were evaluated for Astra, GPT-5.5, Fable 5.1, and Gemini 3.7 Flash; N1 was retained for o3, GPT-5.6 Sol, Opus 5, and Grok 4.20 Reasoning. The eight-model panel was specified before the additional field calls. All retained configurations were included in the field distribution, and none was removed on the basis of its field score. No model weights were updated.

The original request templates were reused with one native PNG per call. Prompts, schemas, sampling settings, and the original 1,200-token output caps were preserved; input was checked against a 4,000-token limit. One primary judgment was obtained for each of 316 chips under each configuration, yielding 8,848 valid chip scores. Five previously completed configurations were reused, and the remaining 23 were evaluated with the same requests apart from the substituted image. A seeded single-view selection and an all-view analysis were specified before these calls. The latter averaged chip log odds within contacts. Full configuration scores and request settings are given in Appendix A.

Prompt definitions were part of the experimental conditions. N0-N2 asked whether a discrete object could be distinguished from seabed structure. N3, N4, and R0 explicitly asked about ordnance versus other detected objects. N4 requested class probabilities together with highlight, shadow, geometric, cylindrical-regularity, and debris-irregularity scores. These descriptions were generated from the image; no external measurements, CLIP embeddings, or classifier predictions were supplied. The class probabilities, rather than a fitted combination of the descriptive fields, determined the direct N4 verdict score. The two class values were normalized by their sum before transformation and aggregation. Score directions were fixed by the original procedures.

Repeatability was evaluated with 776 fresh judgments. GPT-5.5/N4 and Astra/N2 were each repeated on all 316 field chips. For each of the six models receiving additional field evaluations, N1 was also repeated on one archived chip from each of 24 development contacts, sampled as 12 contacts per class with seed 20260920. The controls were interleaved with the primary evaluations and reused the original request bodies and image bytes. Probability changes, class agreement, rank correlation, and paired field AUC differences were calculated. Replication scores remained separate from the primary estimates.

\subsection{Tutor-Student Instruction and Structured Evidence}
A tutor-student procedure transferred classification criteria through a written document. The student received a sonar chip and the current criteria, with numerical measurements or classifier assistance according to the condition. The assisted condition supplied a separate frozen-CLIP probe's probability. After selected errors, the tutor received the chip, label, measurements, and student response and revised the criteria. Both roles used the archived Opus 5 model. Development groups were divided into teaching, monitoring, and evaluation pools of 68, 34, and 36 groups. Thirteen rounds were completed for each of three seeds, after which the final document was fixed. Saved chip predictions were averaged over each of the 41 field contacts.

The GPT-5.5/N4 and Astra/N4 observation analyses used highlight strength, shadow evidence, geometric consistency, cylindrical regularity, and debris irregularity. Their contact means were evaluated as observation scores. For Astra, the direction of each field was fixed from its association across the 138 development groups before the follow-up field scores were calculated. All five fields were retained. The GPT-5.5 debris field's direction had likewise been fixed on development data, and its field association was checked in a fresh N4 replication. Separately, three GPT-5.5 logistic readouts were fitted to a 108-family development subset using five grouped folds: a scalar probability readout; probability plus five observation means; and those means plus six across-view standard deviations. Standardization and logistic fits used development data only, with inverse regularization C equal to one. Four selected views per contact were retained, except that three were available for the wheel contact.

The same three readout definitions were extended to Astra using the identical 108-group, 432-chip development selection. Sixty-eight matching archived responses were retained and 364 missing views were obtained. The mappings were fitted on development data and evaluated separately on original and independently repeated field observations, using the same 163 selected field chips. The development-fitted readouts and the unmodified class verdict were treated as separate methods.

Contact dossiers supplied numerical morphology or classifier-related summaries to a text-only LLM. No images or CLIP embedding vectors were included. The morphology-only condition contained image-derived descriptors. The classifier-assisted condition additionally supplied fine-tuned CLIP predictions, whose contact mean was retained as a reference. The structure-emphasized condition included classifier-derived attribution and retrieval summaries and was developed after field inspection. Five Opus 5 assessments were averaged per contact. These conditions tested alternative forms of evidence interpretation while preserving the information supplied in each procedure.

\subsection{Matched Image, Measurement, and Joint Inputs}
A separate experiment compared three input conditions within an earlier five-model selection: o3, GPT-5.5, GPT-5.2, Astra, and GPT-5.6 Sol. Image-only requests contained a contact sheet with all recorded views. Measurement-only requests contained means and standard deviations of 12 deterministic image descriptors, together with percentiles relative to development contacts. Joint requests contained the identical contact sheet and numerical block. The descriptors characterized highlight size and shape, dark regions, and intensity contrast; their definitions are summarized in Appendix B.

All three conditions used a common UXO-versus-clutter prompt. Images were displayed as complete arrays at two-times nearest-neighbor scale. Three judgments were obtained per model, condition, and contact, giving 1,845 calls. Requests used a 4,000-token input limit, a 1,500-token output cap, and low reasoning effort. Repeated normalized probabilities were averaged to obtain one score per contact. Classifier scores, embedding retrieval, labels, identities, and coordinates were excluded from these prompts.

Complementarity was examined using image/measurement score correlations, class-conditional correlations, decision agreement at 0.5, and paired joint-minus-single-input AUC differences. A fixed equal-weight average of the separate image and measurement scores was retained as an additional comparison. No combination weight was fitted on field labels. The matched-input experiment was reported separately from the original individual-chip configurations because it changed both presentation and prompting.

A subsequent Astra/N4 experiment preserved individual-chip presentation and the original N4 schema, sampling defaults, 1,200-token output cap, and mean-log-odds pooling. A fresh image-only repeat, a measurement-only condition, and a joint condition were interleaved over all 316 chips. Joint requests appended only the chip's 12 descriptors and development-relative percentiles; measurement-only requests removed the image and identified the available evidence. Percentiles were calculated from the 1,001 development chips without class labels. The same 41 contacts and original selected-view identities were retained. All 316 image-only repeat requests matched the original complete request hashes.

\subsection{From Scores to Dig Priorities}
The standardized frozen-CLIP classifier ordered the 41 field contacts by decreasing mean chip probability. Astra/N4 was added as the highest-AUC direct LLM in the retained panel, using its unchanged all-view mean log odds. Each contact appeared once in each ranking. Labels were then used to assess the orderings. For display, Astra log odds were transformed by the logistic function; this monotonic transformation left its ranking and default decision boundary unchanged. Neither ranking contained tied scores. Cumulative recall was calculated along each list, and recovery was summarized at increasing clutter budgets. Ideal ranking and the expected random ordering were included as descriptive references. Dig-list selection represented candidate prioritization, with the number of investigations serving as the effort unit.

\section{Results}
\subsection{Representation Transfer to Sonar}
Frozen CLIP features supported strong discrimination on the common field cohort (Table III). Supervised readouts achieved AUCs of 0.865-0.882. The L2-normalized and standardized PCA/logistic variants both achieved 0.882, while the raw-feature variant achieved 0.878. Fine-tuned CLIP achieved 0.878 and fine-tuned ResNet-18 achieved 0.733. The standardized frozen-CLIP readout was retained as the reference for look-count and dig-list analyses.

\begin{table*}[!t]\caption{Visual representation transfer on 41 field contacts. OOF values describe compatible development evaluations. All field intervals used the common contact-bootstrap procedure.}
\centering\fontsize{8}{9.5}\selectfont\begin{tabularx}{\textwidth}{@{}>{\hsize=1.3800000000000001\hsize\linewidth=\hsize\raggedright\arraybackslash}X >{\hsize=0.5700000000000001\hsize\linewidth=\hsize\raggedright\arraybackslash}X >{\hsize=1.0499999999999998\hsize\linewidth=\hsize\raggedright\arraybackslash}X@{}}\toprule
Representation and readout & Development OOF AUC & Field AUC [95\% interval]\\\midrule
ResNet-18, last-stage fine-tuning & 0.861 & 0.733 [0.542, 0.896]\\
CLIP, last-block fine-tuning & 0.780 & 0.878 [0.736, 0.979]\\
Frozen CLIP + neural probe & 0.743 & 0.865 [0.733, 0.962]\\
Frozen CLIP + raw PCA + logistic & 0.817 & 0.878 [0.740, 0.979]\\
Frozen CLIP + L2 PCA + logistic & 0.818 & 0.882 [0.747, 0.979]\\
Frozen CLIP + standardized PCA + logistic & 0.815 & 0.882 [0.747, 0.979]\\
Frozen CLIP probes, four-seed ensemble & Not available & 0.882 [0.757, 0.976]\\
Frozen CLIP image-text similarity & Not evaluated & 0.778 [0.615, 0.910]\\
\bottomrule\end{tabularx}\end{table*}
The four-seed ensemble lacked compatible saved development OOF predictions. For image-text similarity, description and direction selection used the full development set rather than an OOF selection procedure.

Image-text similarity achieved field AUC 0.778 using the original frozen encoders and development-selected descriptions. Thus, both supervised visual readouts and image-text comparison transferred useful ranking information to the field contacts. The highest frozen-readout performance was obtained with a compact supervised mapping of the pretrained visual features.

\subsection{Classification with Fewer Looks}
Additional looks increased expected discrimination within fixed contact cohorts (Fig. 3). On the 36-contact six-look cohort, expected AUC increased from 0.696 with one random look to 0.831 with six. Five looks achieved 0.819. On the 22-contact eight-look cohort, six looks achieved 0.887 and all eight achieved 0.917. Contact populations were held fixed within each curve.

\begin{figure*}[!t]\centering\includegraphics[width=\textwidth]{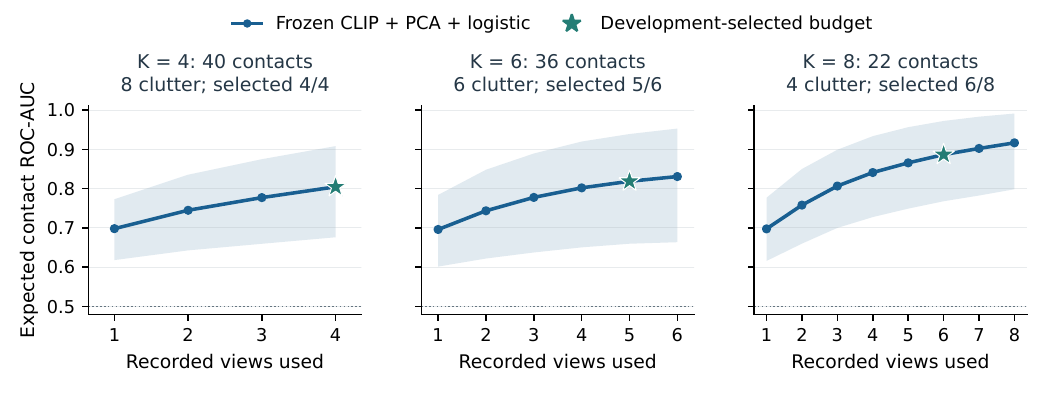}
\caption{Expected classification performance by number of recorded looks. Shaded regions show pointwise 95\% contact-bootstrap intervals. Stars indicate development-selected budgets retaining 95\% of above-chance discrimination. Cohort sizes and clutter counts are shown in each panel.}\end{figure*}
\begin{table*}[!t]\caption{Reduced-look budgets selected on development data and evaluated within fixed field cohorts. Changes compare the selected number of looks with K looks on the same contacts.}
\centering\fontsize{8}{9.5}\selectfont\begin{tabularx}{\textwidth}{@{}>{\hsize=0.72\hsize\linewidth=\hsize\raggedright\arraybackslash}X >{\hsize=0.96\hsize\linewidth=\hsize\raggedright\arraybackslash}X >{\hsize=0.88\hsize\linewidth=\hsize\raggedright\arraybackslash}X >{\hsize=1.44\hsize\linewidth=\hsize\raggedright\arraybackslash}X@{}}\toprule
Looks used / available & Contacts (UXO / clutter) & AUC: used / all & Change [95\% interval]\\\midrule
4 / 4 & 40 (32 / 8) & 0.805 / 0.805 & +0.000 [+0.000, +0.000]\\
5 / 6 & 36 (30 / 6) & 0.819 / 0.831 & -0.012 [-0.024, +0.001]\\
6 / 8 & 22 (18 / 4) & 0.887 / 0.917 & -0.030 [-0.051, -0.013]\\
\bottomrule\end{tabularx}\end{table*}
Using five rather than six looks retained expected AUC within 0.012 of the full budget, and using six rather than eight retained AUC within 0.030 (Table IV). The five-of-six comparison met the specified 0.05-loss uncertainty criterion. The six-of-eight adjusted upper loss bound was 0.053. These results quantified a practical tradeoff: substantial discrimination was retained with fewer looks, while the additional recorded views improved average ranking.

\subsection{Language Models and Evidence Composition}
\subsubsection{Direct Classification and Multiple-Look Aggregation}
All 28 retained configurations were evaluated on the same 41 field contacts (Fig. 4). Astra/N4 achieved the highest direct-classification AUC, 0.684, with all recorded views. Its selected-view AUC was 0.602. At the fixed zero-log-odds threshold, all-view aggregation yielded 85.4\% object accuracy (35/41), 96.9\% sensitivity (31/32), and 44.4\% specificity (4/9); balanced accuracy was 70.7\%. Selected-view accuracy was 56.1\%. This result was obtained from image-only requests with structured outputs and contact-level pooling, without external numerical inputs or classifier assistance.

\begin{figure*}[!t]\centering\includegraphics[width=6.0in]{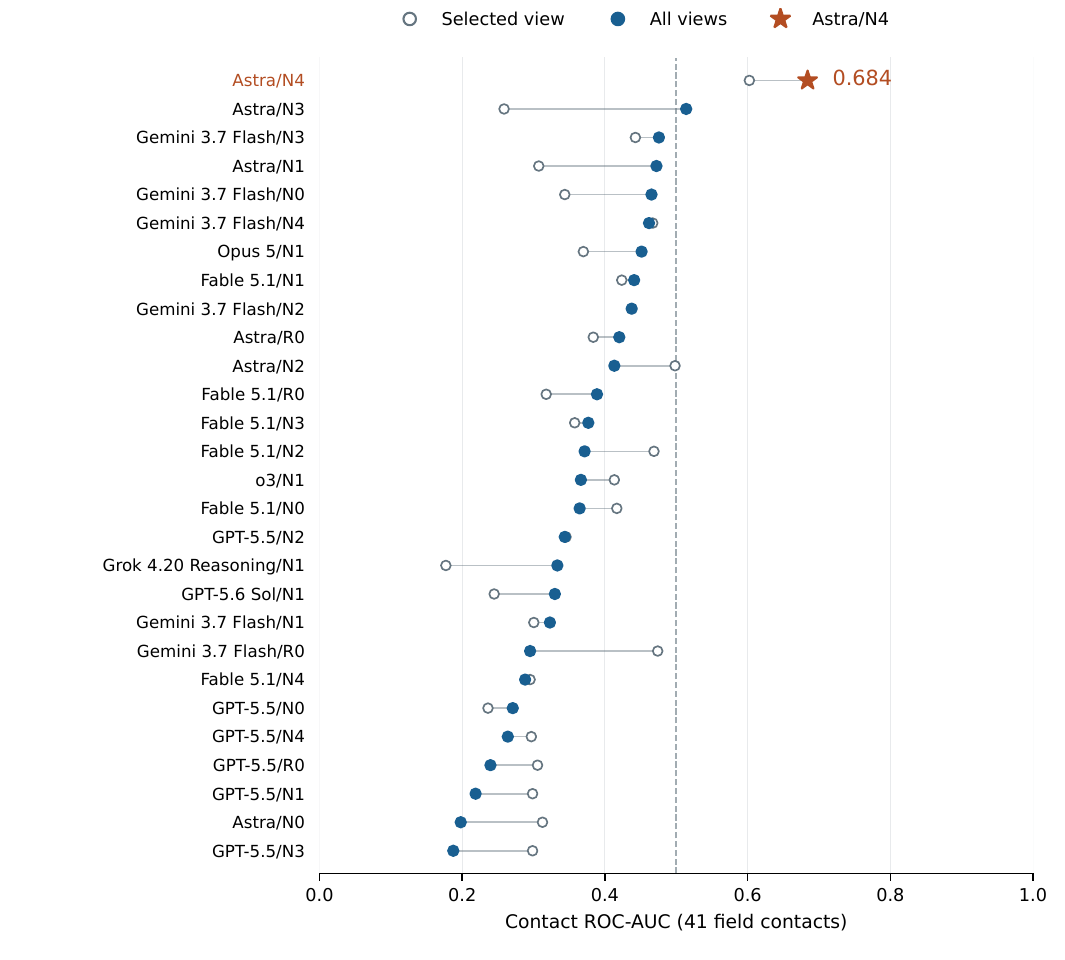}
\caption{Direct-LLM AUCs on the common 41-contact field cohort. Each row represents one retained model-prompt configuration, ordered by all-view AUC. Open circles show the seeded selected-view estimate; filled symbols show mean-log-odds aggregation across all views. Astra/N4 is marked by a colored star at 0.684. The dashed line denotes chance ranking. Replication controls are excluded from these primary estimates.}\end{figure*}
The complete configuration scores are reported in Tables X-XI. Astra/N4 combined an explicitly ordnance-focused task definition with structured visual descriptions. The remaining configurations yielded all-view AUCs from 0.188 to 0.514. The full distribution retained this model-prompt variation rather than treating prompt variants as interchangeable.

The earlier field replication controls produced all-view contact rank correlations of 0.832 for GPT-5.5/N4 and 0.834 for Astra/N2 (Table XVIII). The highest original panel result, Astra/N4, was subsequently assessed in two additional complete passes, with its class probabilities and structured observation scores evaluated together.

\subsubsection{Repeatability of Class and Observation Scores}
The N4 response contained both a class-probability estimate and named observation scores. For the reliability comparison, direct class scores were pooled using the original mean chip log odds. Debris-observation values were averaged across the same views, with the positive ranking direction retained from the 138-group development archive. All three runs used the same 41 contacts and 316 chips.

\begin{table*}[!t]\caption{Astra/N4 reliability on fixed field data. Run 1 was the original benchmark; runs 2 and 3 were independent repetitions with unchanged requests. The two outputs were extracted from the same responses. SD was calculated across the three AUCs, and the 95\% Student-t interval described their mean, with two degrees of freedom. These were run-level intervals, not contact-bootstrap intervals or intervals for a future run.}
\centering\fontsize{8}{9.5}\selectfont\begin{tabularx}{\textwidth}{@{}>{\hsize=1.5\hsize\linewidth=\hsize\raggedright\arraybackslash}X >{\hsize=0.72\hsize\linewidth=\hsize\raggedright\arraybackslash}X >{\hsize=0.72\hsize\linewidth=\hsize\raggedright\arraybackslash}X >{\hsize=0.72\hsize\linewidth=\hsize\raggedright\arraybackslash}X >{\hsize=1.02\hsize\linewidth=\hsize\raggedright\arraybackslash}X >{\hsize=1.32\hsize\linewidth=\hsize\raggedright\arraybackslash}X@{}}\toprule
Astra/N4 output & Run 1 AUC & Run 2 AUC & Run 3 AUC & Mean (SD) & Mean AUC 95\% CI\\\midrule
Direct classification & 0.6840 & 0.4028 & 0.4514 & 0.513 (0.150) & [0.139, 0.886]\\
Debris-observation score & 0.7604 & 0.7500 & 0.8125 & 0.774 (0.033) & [0.691, 0.857]\\
\bottomrule\end{tabularx}\end{table*}
Direct class probabilities and debris-observation scores were obtained from the same image requests in each run. Mean AUC was 0.513 for direct classification and 0.774 for debris-based ranking (Table V). Contact ordering was also more repeatable for the debris score: pairwise Spearman correlations ranged from 0.864 to 0.903, compared with -0.134 to 0.293 for direct class probabilities. Thus, more stable discrimination and contact ordering were obtained from the structured observation field than from the direct class score. The original 0.684 panel estimate was retained separately from the three-run summary.

The distinction between observation scoring and class-probability formation provided a basis for examining evidence-assisted decisions. Written criteria, fitted readouts, and numerical dossiers supplied different mappings from contact evidence to a class score. Their results were considered alongside the repeatable ranking already present in the debris-observation field.

\subsubsection{Evidence-Assisted Classification}
Tutor-student instruction transferred task-specific criteria through a written document (Table XII). Classifier-assisted tutor-student AUCs ranged from 0.622 to 0.778, with a mean of 0.699 and sample standard deviation 0.078 across three seeds. The fixed documents preserved the criteria transferred from development examples to subsequent judgments.

Structured observation readouts supplied a learned mapping from generated evidence to class scores. For GPT-5.5, probability alone achieved field AUC 0.498 and probability with observation means achieved 0.521. The Astra means-and-disagreement readout achieved 0.542 on original responses and 0.701 on the first-repeat responses (Table XV). All estimates used the same 41 contacts. Individual observation fields were also informative: the GPT-5.5 debris association achieved 0.745 and 0.701 in its two evaluations, and Astra's cylindrical-regularity score achieved 0.729 and 0.736 with its development-selected decreasing direction. All five original Astra observation associations were retained in Table XIII.

Morphology-only dossier reasoning achieved AUC 0.668 from numerical text evidence. Classifier-assisted reasoning achieved 0.889 against the supplied classifier's 0.878, while the structure-emphasized dossier achieved 0.788. These results connected the observation-based ranking analysis to more explicit forms of evidence interpretation. Fig. 5 organized the original common-field estimates by representation and evidence type; repeated-run reliability was summarized separately in Table V.

\begin{figure*}[!t]\centering\includegraphics[width=6.15in]{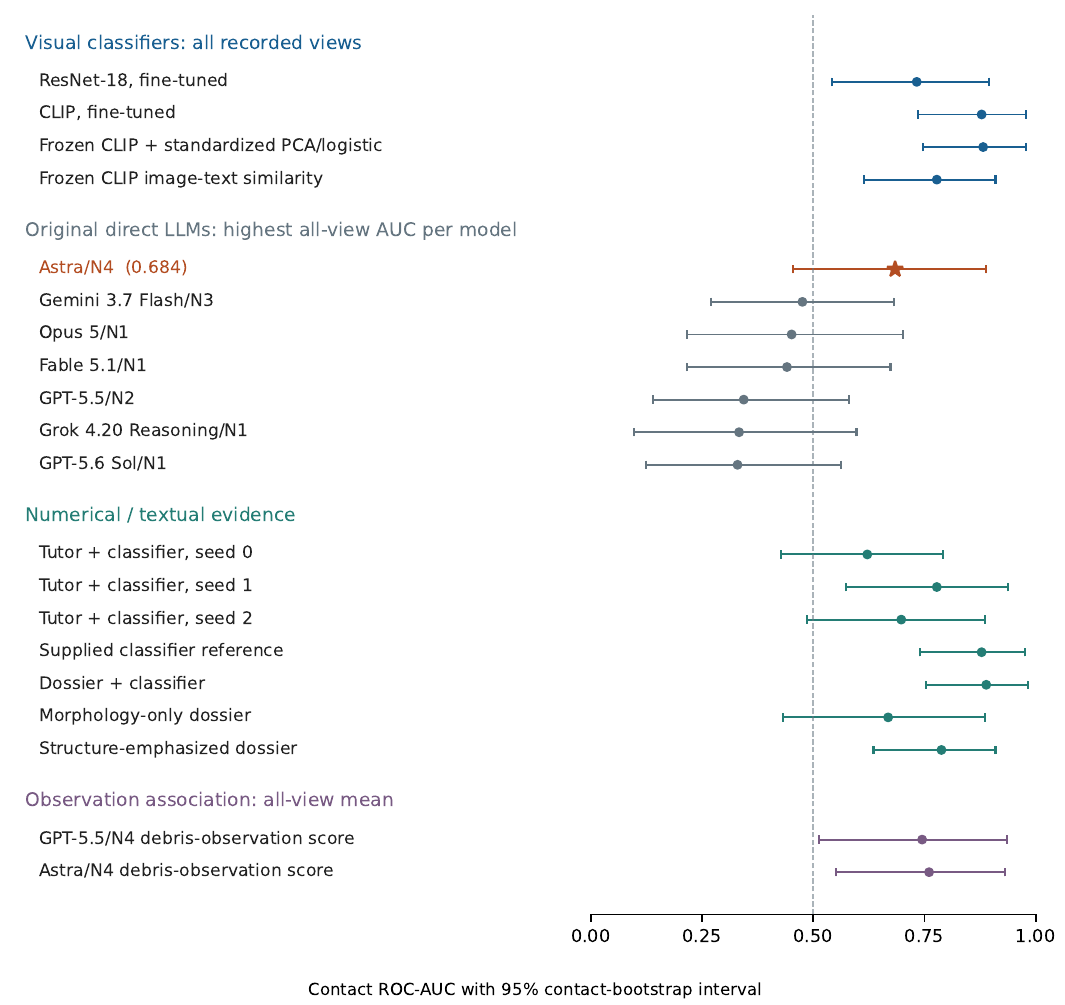}
\caption{Original field estimates on the same 41 contacts. The direct-LLM group shows each available model's highest all-view configuration from the retained panel, with Astra/N4 highlighted. The unavailable o3 model is omitted from this figure. Other groups identify visual readouts, evidence-assisted judgments, and original observation associations. All bars are 95\% contact-bootstrap intervals. Astra's three-run reliability is reported in Table V, and its measurement-only and joint-input results are reported in Table XIV.}\end{figure*}
\subsubsection{Matched Numerical and Image Inputs}
The matched-input experiment compared the evidence supplied to the model: images, numerical descriptors, and their combination (Table VI). Measurement-only AUC exceeded image-only AUC for all five models. Astra achieved the highest estimate, 0.592, with measurements alone. Joint-input point estimates exceeded image-only estimates for GPT-5.5, GPT-5.2, and Astra. Across models, image/measurement Spearman correlations ranged from 0.190 to 0.405. Paired AUC differences are provided in Appendix C.

\begin{table*}[!t]\caption{Matched image, measurement, and joint-input AUCs with 95\% intervals. All five models used the same 41 contacts, all recorded looks, a common UXO/clutter prompt, and three judgments per condition.}
\centering\fontsize{8}{9.5}\selectfont\begin{tabularx}{\textwidth}{@{}>{\hsize=0.64\hsize\linewidth=\hsize\raggedright\arraybackslash}X >{\hsize=1.12\hsize\linewidth=\hsize\raggedright\arraybackslash}X >{\hsize=1.12\hsize\linewidth=\hsize\raggedright\arraybackslash}X >{\hsize=1.12\hsize\linewidth=\hsize\raggedright\arraybackslash}X@{}}\toprule
Model & Images & Measurements & Joint\\\midrule
o3 & 0.326 [0.111, 0.583] & 0.354 [0.158, 0.563] & 0.259 [0.057, 0.498]\\
GPT-5.5 & 0.363 [0.163, 0.575] & 0.465 [0.253, 0.684] & 0.470 [0.257, 0.681]\\
GPT-5.2 & 0.253 [0.089, 0.446] & 0.358 [0.172, 0.566] & 0.377 [0.174, 0.594]\\
Astra & 0.380 [0.161, 0.608] & 0.592 [0.375, 0.800] & 0.441 [0.205, 0.681]\\
GPT-5.6 Sol & 0.394 [0.167, 0.632] & 0.491 [0.248, 0.733] & 0.380 [0.149, 0.628]\\
\bottomrule\end{tabularx}\end{table*}
In the individual-chip N4 follow-up, measurements alone achieved AUC 0.632, the fresh image-only repeat achieved 0.403, and joint input achieved 0.417 (Table XIV). Image-only and measurement-only scores had Spearman correlation 0.144. The paired measurement-minus-image AUC difference was +0.229, with a 95\% interval of [-0.076, +0.503]; joint-minus-image was +0.014 [-0.271, +0.306]. Thus, numerical descriptors supplied a distinct ranking, while their addition to the image prompt produced little change in the observed AUC. The evidence comparisons supported separating observation extraction, numerical interpretation, and class-decision formation.

\subsection{Dig Prioritization}
The reliability comparison was extended from overall discrimination to investigation outcomes. The frozen-CLIP reference and the original Astra class and debris scores were first displayed as ranked contact lists (Fig. 6). Recovery was then evaluated separately for all three Astra runs at common investigation and clutter budgets (Table VII and Fig. 7).

\begin{figure*}[!t]\centering\includegraphics[width=\textwidth]{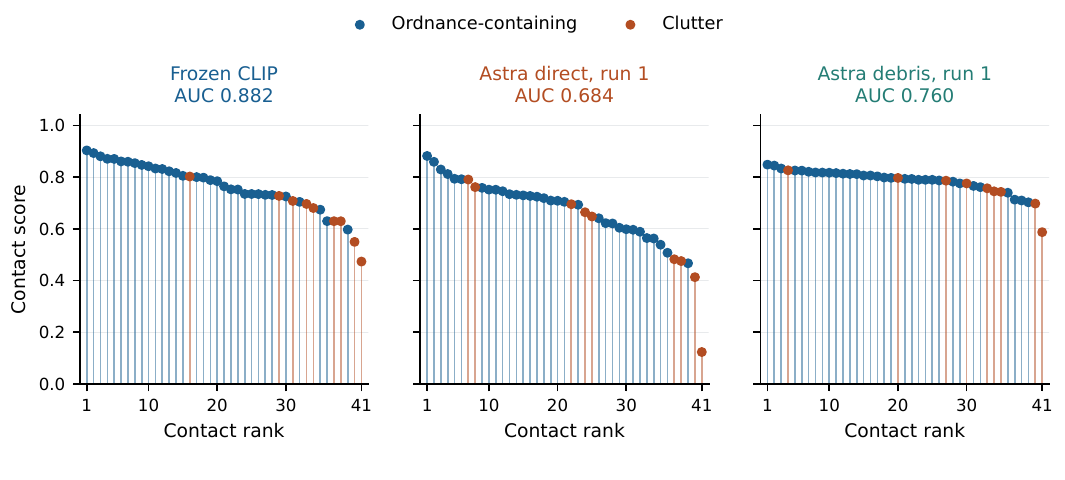}
\caption{Original ranked contact scores on the same 41 contacts. Colors show the recorded ordnance-containing and clutter classes. CLIP scores are mean chip probabilities, Astra direct scores are logistic transforms of mean chip log odds, and Astra debris scores are mean observation values with the development-fixed positive direction. Scores share a zero-to-one display scale, not a common probability calibration. Tied contacts are ordered by identifier for display only; recovery summaries average over within-tie permutations.}\end{figure*}
At a budget of 15 investigations, 14 ordnance-containing contacts were recovered by the debris ranking in each run, compared with 13, 11, and 12 for direct classification. Frozen CLIP recovered 15. At 28 investigations, debris scores recovered 23-25 positives across runs and direct scores recovered 20-23; the CLIP reference recovered 27. The observation-score advantage therefore extended to the early portion of the dig list.

\begin{table*}[!t]\caption{Retrospective recovery of ordnance-containing contacts out of 32 positives. Fixed investigation budgets and maximum clutter budgets were applied to the same 41 contacts. Astra run numbers match Table V; frozen CLIP is an unchanged reference. Clutter-budget entries are the greatest recovery attained by a score threshold allowing at most that many clutter contacts. Exact-score ties were handled as specified in Section III-C. The original CLIP/direct-Astra comparison is retained in Table XIX.}
\centering\fontsize{8}{9.5}\selectfont\begin{tabularx}{\textwidth}{@{}>{\hsize=1.68\hsize\linewidth=\hsize\raggedright\arraybackslash}X >{\hsize=0.56\hsize\linewidth=\hsize\raggedright\arraybackslash}X >{\hsize=0.91\hsize\linewidth=\hsize\raggedright\arraybackslash}X >{\hsize=0.91\hsize\linewidth=\hsize\raggedright\arraybackslash}X >{\hsize=0.91\hsize\linewidth=\hsize\raggedright\arraybackslash}X >{\hsize=1.015\hsize\linewidth=\hsize\raggedright\arraybackslash}X >{\hsize=1.015\hsize\linewidth=\hsize\raggedright\arraybackslash}X@{}}\toprule
Ranking score & Run & UXO at 15 digs & UXO at 28 digs & UXO at 32 digs & UXO at 1 clutter & UXO at 3 clutter\\\midrule
Frozen CLIP & Fixed & 15 & 27 & 29 & 27 & 29\\
Astra direct & 1 & 13 & 23 & 27 & 6 & 20\\
Astra direct & 2 & 11 & 20 & 24 & 5 & 11\\
Astra direct & 3 & 12 & 22 & 24 & 2 & 12\\
Astra debris & 1 & 14 & 25 & 28 & 18 & 26\\
Astra debris & 2 & 14 & 23 & 27 & 16 & 22\\
Astra debris & 3 & 14 & 25 & 29 & 20 & 29\\
\bottomrule\end{tabularx}\end{table*}
With one clutter investigation allowed, debris-based recovery was 18, 16, and 20 positives across the three runs, compared with 6, 5, and 2 for direct classification. These corresponded to recall ranges of 50.0-62.5\% and 6.3-18.8\%, respectively. The CLIP reference recovered 27 positives, or 84.4\%, at the same clutter budget. With three clutter investigations allowed, debris scores recovered 22-29 positives and direct scores recovered 11-20, while CLIP recovered 29. Thus, more consistent overall rankings from the debris field were accompanied by useful early recovery, with remaining variation at individual operating points.

\begin{figure*}[!t]\centering\includegraphics[width=6.5in]{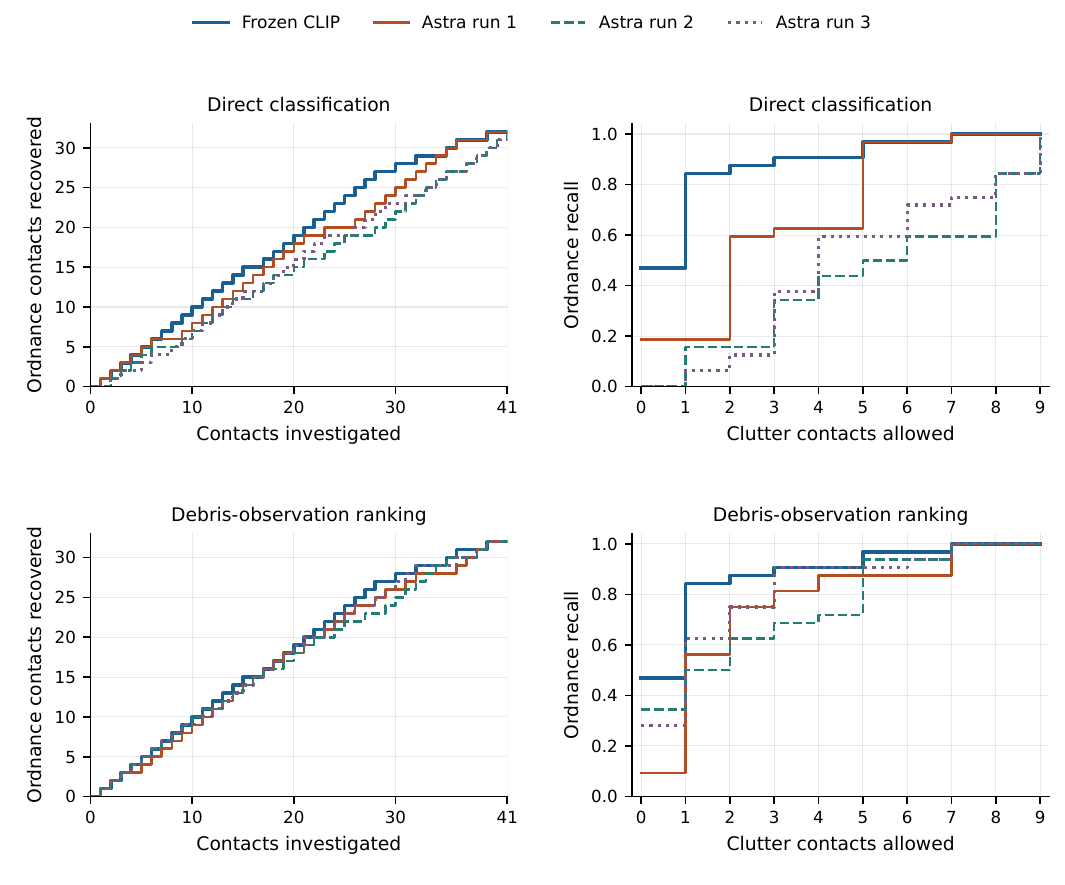}
\caption{Repeated-run dig outcomes on the same 41 contacts. Top: direct Astra class scores. Bottom: Astra debris-observation scores. Left: expected ordnance recovery at fixed investigation counts, averaging within exact-score ties. Right: maximum recall attained at score thresholds permitting each clutter budget. Each Astra line represents a complete run, and the same frozen-CLIP reference is shown in every panel. These are observed run curves, not confidence bands.}\end{figure*}
At their specified classification thresholds, the original Astra/N4 and development-selected CLIP reference each identified 31 positives; Astra flagged five clutter contacts and CLIP flagged seven (Table XVII). These original threshold results were retained separately from repeated ranking performance. Fixed-threshold accuracy, early recovery, clutter cost, and repeatability described different aspects of the investigation decision.

\section{Discussion}
The four analyses connected the quality of a learned representation to the evidence available for a contact and the investigation decisions made from its score. Frozen CLIP features provided the strongest visual-classifier field ranking, with AUC 0.882 from a supervised readout. Image-text similarity also transferred useful information, reaching 0.778 without encoder adaptation. These findings established pretrained visual representations as a productive starting point for the evaluated sonar classification problem. They also showed that encoder fine-tuning was not required to obtain the strongest observed point estimate.

Look-count analysis added an acquisition dimension to this result. Additional recorded views increased expected AUC, while reduced budgets retained much of the available discrimination. Five of six looks achieved 0.819 against 0.831 at the full budget; six of eight achieved 0.887 against 0.917. This gives a quantitative basis for studying efficient contact revisits. A next-stage acquisition policy could combine a target performance level with the expected information gained from another view, using measured revisit costs and acquisition geometry.

Astra/N4 provided the clearest distinction between observation scoring and class-decision formation. Its initial direct-classification AUC of 0.684 was followed by substantial variation across unchanged requests: three-run mean AUC was 0.513, with sample standard deviation 0.150. By contrast, a mean AUC of 0.774 and standard deviation 0.033 were obtained from the debris-observation scores generated in those same responses. Contact ordering was also much more consistent for the debris field, with pairwise Spearman correlations of 0.864-0.903. Useful and repeatable ranking information was therefore expressed in a structured observation score even when the direct class-probability ranking was unstable. This result supported separating observation extraction from the mapping of observations to UXO decisions.

Numerical and textual evidence supplied complementary ways of forming a decision from contact evidence. Morphology-only dossier reasoning achieved 0.668, and classifier-assisted tutor-student instruction averaged 0.699 across seeds. Written criteria encoded task knowledge, while fitted readouts provided an explicit statistical mapping from observations to scores. The Astra means-and-disagreement readout reached 0.701 on the first-repeat responses and 0.542 on the original responses. Its dependence on the supplied observations emphasized the value of evaluating an entire observation-to-decision procedure across runs. The debris field was interpreted as an empirical ranking score with a development-fixed direction; its positive UXO association did not constitute validation of the field name's literal clutter meaning.

Combining evidence remained a focused research opportunity. Measurements alone achieved the highest AUC in the controlled N4 follow-up, 0.632, and their ranking had low correlation with the image-only scores. Appending those measurements to the image prompt yielded AUC 0.417. The next modeling step therefore concerns how evidence is combined: development-trained fusion, calibrated observation readouts, and explicit criteria offer testable alternatives to simply placing both modalities in one prompt. Classifier-assisted dossier performance closely tracked the supplied classifier reference, providing a useful supervised benchmark for these comparisons.

The dig analysis gave the repeatability result an operational interpretation. Fourteen positives were recovered in the first 15 investigations by every Astra debris ranking. With one clutter investigation allowed, these rankings recovered 16-20 positives, compared with 2-6 for direct Astra scores and 27 for frozen CLIP. The visual reference therefore retained the strongest recovery at this low-clutter operating point, while the observation score provided a more consistent LLM-derived alternative to direct class probabilities. Original threshold accuracy and repeated ranking performance described different properties of the decision process. Prospective use would additionally incorporate travel, accessibility, excavation effort, and the consequences of leaving a contact uninvestigated.

The study's scope was defined by a small, repeatedly inspected field cohort with nine clutter contacts. Astra/N4 was selected for follow-up after its original panel result, and the observation analysis was retrospective. Original regimes differed in supervision and evidence; some exploratory prompts followed field inspection, and hosted model versions could vary between call dates. Original dossier wording and evidence identifiers were retained for comparability. The three-run Student-t intervals were descriptive estimates under a normal-run-effects approximation on fixed data, whereas contact-bootstrap intervals represented cohort-sampling uncertainty. More runs and independent sites would refine both the reliability and transfer estimates. The single-selected-view comparison was not an expected look-count curve, and supplied contact chips did not represent full survey coverage.

Further research should prioritize labeled surveys spanning more sites, clutter types, burial states, orientations, and sediment conditions, with verified identities and stable evaluation splits. The immediate LLM priority is to connect repeatable observation signals to calibrated class decisions. Sonar-specific descriptors, observation readouts, and fusion with numerical measurements should be fitted on development data and evaluated across repeated calls and independent field sites. Controlled experiments should vary look count and evidence composition around those fixed procedures. Prospective dig studies should then measure early recovery, missed ordnance, clutter cost, investigation time, and coverage. This sequence would test whether repeatable observation-based ranking can be converted into reliable classification and practical reductions in investigation effort.

\section{Conclusion}
Pretrained visual representations supported sonar UXO-versus-clutter classification, with frozen CLIP readouts achieving field AUC 0.882 on the evaluated 41-contact cohort. Additional looks improved expected discrimination while reduced look budgets retained much of the available performance. Astra/N4 reached 0.684 in the original direct-LLM panel, but the central repeated-run finding was the contrast between its two outputs: substantially more stable discrimination and contact ordering were obtained from debris-observation scores than from direct class probabilities. Their three-run mean AUCs were 0.774 and 0.513, respectively. This observation-based ranking recovered 14 positives within the first 15 investigations in every run. Numerical measurements, written criteria, and fitted readouts supplied complementary approaches to connecting such evidence with class decisions. The results supported repeatable observation extraction, development-trained decision mappings, and evaluation in terms of investigation outcomes as priorities for further LLM work on sonar.

\section*{Data and Code Availability}
The analyses used supplied development and Sequim Bay survey records. A public release and redistribution license for those records were not established for this draft. The manuscript package includes numerical figure data, model-setting summaries, and reproducible document-generation scripts. Access conditions for the underlying survey data and full prediction archives are to be specified with the data custodians before submission.

\FloatBarrier

\FloatBarrier
\appendices
\section{Model and Prompt Specifications}
\subsection{Visual Models and Score Definitions}
CLIP ViT-B/32 provided a 768-coordinate vision representation for supervised readouts and a 512-coordinate projected space for image-text similarity. The neural CLIP head used layer normalization, dropout 0.5, and one linear output. Neural optimization used head learning rate 0.001, fine-tuned-backbone learning rate 0.00001, weight decay 0.0001, and early-stopping patience five. Final training durations were the medians of the fold-selected durations. Logistic PCA used full SVD, with preprocessing and regularization selected inside grouped training folds.

The selected image-text descriptions were "an object standing proud of the seafloor" and "flat rippled sediment". The development-selected sign was -1, applied to the difference between the two cosine similarities before contact averaging.

For normalized class probability p, direct all-view scores were means of log(p / (1 - p)), with the original parser's boundary handling retained. Probability-based supervised, tutor, and matched-input scores were averaged on the probability scale. Dossier scores were averaged across five assessments. These aggregation choices were preserved rather than selected from field AUC.

\subsection{Original LLM Configurations}
\begin{table*}[!t]\caption{Original request settings for all eight models and 28 retained configurations. Prompt groups share the displayed settings. Provider default indicates that a setting was omitted from the archived request, not an assumed numerical value. Full gateway aliases and request bodies are supplied in the machine-readable supplement.}
\centering\fontsize{8}{9.5}\selectfont\begin{tabularx}{\textwidth}{@{}>{\hsize=1.28\hsize\linewidth=\hsize\raggedright\arraybackslash}X >{\hsize=1.04\hsize\linewidth=\hsize\raggedright\arraybackslash}X >{\hsize=1.04\hsize\linewidth=\hsize\raggedright\arraybackslash}X >{\hsize=0.64\hsize\linewidth=\hsize\raggedright\arraybackslash}X@{}}\toprule
Configuration & Sampling setting & Reasoning setting & Output cap\\\midrule
Astra: N0-N4, R0 & Provider default & Provider default & 1,200\\
GPT-5.6 Sol: N1 & Provider default & Provider default & 1,200\\
GPT-5.5: N0-N4, R0 & Provider default & Provider default & 1,200\\
o3: N1 & Provider default & Provider default & 1,200\\
Opus 5: N1 & Provider default & Provider default & 1,200\\
Fable 5.1: N0-N4, R0 & Provider default & Provider default & 1,200\\
Gemini 3.7 Flash: N0-N4, R0 & temperature=0.0 & Provider default & 1,200\\
Grok 4.20 Reasoning: N1 & temperature=0.0 & Provider default & 1,200\\
\bottomrule\end{tabularx}\end{table*}
The retained model aliases were gpt-6-astra-project, gpt-5.6-sol-project, gpt-5.5-project, o3-project, claude-opus-5-project, claude-fable-5-1-project, gemini-3.7-flash-project, and grok-4-20-reasoning-project. The tutor and dossier model was recorded as Opus 5. Original field inference retained one judgment per chip, a maximum of 4,000 input tokens, and the 1,200-token output cap. The earlier matched-input experiment additionally included GPT-5.2 and used a common prompt, low reasoning effort, and a 1,500-token output cap. No field-based score reversal was applied.

\subsection{Prompt Targets and Observation Fields}
The original Astra user instructions for N1, N2, and N4 are reproduced below. The accompanying machine-readable supplement contains all 28 recorded request templates, including system messages, output schemas, settings, and the N0, N3, and R0 variants, with image payloads omitted.

N1 user prompt:

\begin{lstlisting}
Determine whether the supplied sonar chip contains evidence of a
    discrete physical object or only seabed clutter.

    Consider:
    - localized highlight and shadow structure
    - geometric consistency between return and shadow
    - contrast with surrounding seabed
    - whether the structure is compact and object-like
    - whether texture alone can explain the return

    Do not assume that a bright region is an object. If evidence is
    ambiguous, express that through the probability rather than adding
    another class.

    Return:
    - label: "toi" or "clutter"
    - p_toi: a number from 0 to 1
    - p_clutter: a number from 0 to 1
    - highlight_strength: a number from 0 to 1
    - shadow_evidence: a number from 0 to 1
    - geometric_consistency: a number from 0 to 1
    - seabed_explanation: a number from 0 to 1
    - evidence: at most 20 words

    p_toi and p_clutter must sum to 1.
\end{lstlisting}
N2 user prompt:

\begin{lstlisting}
Decide whether the image provides sufficient visible evidence of a
    discrete object rather than natural or ambiguous seabed clutter.

    Use "toi" only when object-like geometry or a coherent highlight-shadow
    relationship is visible. Otherwise use "clutter." Express uncertainty
    with probabilities.

    Return:
    - label: "toi" or "clutter"
    - p_toi: a number from 0 to 1
    - p_clutter: a number from 0 to 1
    - evidence: at most 20 words

    p_toi and p_clutter must sum to 1.
\end{lstlisting}
N4 user prompt:

\begin{lstlisting}
The supplied sonar chip is centred on a detected seafloor object. Decide
    whether that object is military ordnance (a projectile, mortar, HEAT round,
    or artillery shell) or some other seafloor object (propeller, wheel, chain,
    anchor, scuba tank, survey monument, loose scrap).

    Both classes are man-made and both produce strong returns, so return
    strength alone does not separate them. Ordnance is a manufactured
    munition: compact, elongated, near-cylindrical, smooth in outline, and
    consistent between aspects. Other debris tends to be irregular,
    asymmetric, branched, or composed of several parts.

    Consider:
    - localized highlight and shadow structure
    - geometric consistency between return and shadow
    - how close the outline is to a smooth elongated cylinder
    - whether the return looks branched, jointed, or multi-part

    If evidence is ambiguous, express that through the probability rather
    than adding another class.

    Return:
    - label: "toi" or "clutter"
    - p_toi: a number from 0 to 1
    - p_clutter: a number from 0 to 1
    - highlight_strength: a number from 0 to 1
    - shadow_evidence: a number from 0 to 1
    - geometric_consistency: a number from 0 to 1
    - cylindrical_regularity: a number from 0 to 1
    - debris_irregularity: a number from 0 to 1
    - evidence: at most 20 words

    p_toi and p_clutter must sum to 1.
\end{lstlisting}
Tutor criteria were fixed after 13 development rounds. The original parser's fallback outputs were retained for 136, 15, and 60 chips in the three classifier-assisted seeds, respectively. The mean seed AUC was reported as a training-seed summary rather than an ensemble AUC. Table IX includes the measurement-and-criteria condition and its object-level shuffled-label training control.

\begin{table*}[!t]\caption{Complete tutor-student seed results on 41 contacts. The shuffled-label condition used permuted labels during teaching; field scores were evaluated against the recorded contact labels. Fallback counts refer to the original response parser and were retained in scoring.}
\centering\fontsize{8}{9.5}\selectfont\begin{tabularx}{\textwidth}{@{}>{\hsize=1.4\hsize\linewidth=\hsize\raggedright\arraybackslash}X >{\hsize=0.4\hsize\linewidth=\hsize\raggedright\arraybackslash}X >{\hsize=1.4\hsize\linewidth=\hsize\raggedright\arraybackslash}X >{\hsize=0.8\hsize\linewidth=\hsize\raggedright\arraybackslash}X@{}}\toprule
Tutor condition & Seed & Field AUC [95\% interval] & Fallback chips / 316\\\midrule
Shuffled-label control & 0 & 0.438 [0.215, 0.674] & 21\\
Shuffled-label control & 1 & 0.438 [0.208, 0.681] & 14\\
Shuffled-label control & 2 & 0.354 [0.118, 0.618] & 1\\
Measurements and criteria & 0 & 0.483 [0.240, 0.729] & 103\\
Measurements and criteria & 1 & 0.385 [0.167, 0.618] & 50\\
Measurements and criteria & 2 & 0.406 [0.198, 0.635] & 24\\
Measurements, criteria, classifier & 0 & 0.622 [0.427, 0.792] & 136\\
Measurements, criteria, classifier & 1 & 0.778 [0.573, 0.938] & 15\\
Measurements, criteria, classifier & 2 & 0.698 [0.486, 0.885] & 60\\
\bottomrule\end{tabularx}\end{table*}
\subsection{Complete Retained Field Panel}
\begin{table*}[!t]\caption{Complete field scores, configurations 1-14 ordered by recorded model and prompt identifier. All configurations used 41 contacts and 316 chips, with the same seeded single-view selection. Accuracy used the original zero-log-odds threshold.}
\centering\fontsize{8}{9.5}\selectfont\begin{tabularx}{\textwidth}{@{}>{\hsize=1.0\hsize\linewidth=\hsize\raggedright\arraybackslash}X >{\hsize=1.12\hsize\linewidth=\hsize\raggedright\arraybackslash}X >{\hsize=1.12\hsize\linewidth=\hsize\raggedright\arraybackslash}X >{\hsize=0.76\hsize\linewidth=\hsize\raggedright\arraybackslash}X@{}}\toprule
Direct configuration & Selected-view AUC [95\% interval] & All-view AUC [95\% interval] & All-view accuracy (\%)\\\midrule
Fable 5.1/N0 & 0.417 [0.198, 0.655] & 0.365 [0.149, 0.601] & 22.0\\
Fable 5.1/N1 & 0.424 [0.210, 0.649] & 0.441 [0.215, 0.674] & 22.0\\
Fable 5.1/N2 & 0.469 [0.215, 0.734] & 0.372 [0.163, 0.601] & 22.0\\
Fable 5.1/N3 & 0.358 [0.181, 0.542] & 0.377 [0.153, 0.618] & 22.0\\
Fable 5.1/N4 & 0.295 [0.116, 0.483] & 0.288 [0.094, 0.507] & 22.0\\
Fable 5.1/R0 & 0.318 [0.123, 0.538] & 0.389 [0.160, 0.635] & 22.0\\
Opus 5/N1 & 0.370 [0.153, 0.618] & 0.451 [0.215, 0.701] & 22.0\\
Gemini 3.7 Flash/N0 & 0.344 [0.135, 0.559] & 0.465 [0.243, 0.705] & 22.0\\
Gemini 3.7 Flash/N1 & 0.300 [0.125, 0.503] & 0.323 [0.125, 0.549] & 22.0\\
Gemini 3.7 Flash/N2 & 0.438 [0.226, 0.651] & 0.438 [0.219, 0.674] & 22.0\\
Gemini 3.7 Flash/N3 & 0.443 [0.253, 0.630] & 0.476 [0.271, 0.681] & 22.0\\
Gemini 3.7 Flash/N4 & 0.467 [0.234, 0.705] & 0.462 [0.226, 0.701] & 22.0\\
Gemini 3.7 Flash/R0 & 0.474 [0.257, 0.691] & 0.295 [0.076, 0.542] & 22.0\\
GPT-5.5/N0 & 0.236 [0.097, 0.405] & 0.271 [0.083, 0.493] & 19.5\\
\bottomrule\end{tabularx}\end{table*}
\begin{table*}[!t]\caption{Complete field scores, configurations 15-28. The five previously completed configurations retained their original predictions; replication controls were reported separately.}
\centering\fontsize{8}{9.5}\selectfont\begin{tabularx}{\textwidth}{@{}>{\hsize=1.0\hsize\linewidth=\hsize\raggedright\arraybackslash}X >{\hsize=1.12\hsize\linewidth=\hsize\raggedright\arraybackslash}X >{\hsize=1.12\hsize\linewidth=\hsize\raggedright\arraybackslash}X >{\hsize=0.76\hsize\linewidth=\hsize\raggedright\arraybackslash}X@{}}\toprule
Direct configuration & Selected-view AUC [95\% interval] & All-view AUC [95\% interval] & All-view accuracy (\%)\\\midrule
GPT-5.5/N1 & 0.299 [0.115, 0.509] & 0.219 [0.056, 0.434] & 22.0\\
GPT-5.5/N2 & 0.345 [0.142, 0.571] & 0.344 [0.139, 0.580] & 22.0\\
GPT-5.5/N3 & 0.299 [0.116, 0.502] & 0.188 [0.073, 0.333] & 22.0\\
GPT-5.5/N4 & 0.297 [0.108, 0.514] & 0.264 [0.076, 0.493] & 22.0\\
GPT-5.5/R0 & 0.306 [0.099, 0.547] & 0.240 [0.062, 0.455] & 22.0\\
GPT-5.6 Sol/N1 & 0.245 [0.083, 0.443] & 0.330 [0.125, 0.562] & 22.0\\
Astra/N0 & 0.312 [0.160, 0.486] & 0.198 [0.056, 0.375] & 19.5\\
Astra/N1 & 0.307 [0.156, 0.481] & 0.472 [0.264, 0.688] & 63.4\\
Astra/N2 & 0.498 [0.273, 0.719] & 0.413 [0.177, 0.653] & 22.0\\
Astra/N3 & 0.259 [0.111, 0.431] & 0.514 [0.309, 0.729] & 24.4\\
Astra/N4 & 0.602 [0.424, 0.771] & 0.684 [0.455, 0.889] & 85.4\\
Astra/R0 & 0.384 [0.189, 0.592] & 0.420 [0.194, 0.656] & 22.0\\
Grok 4.20 Reasoning/N1 & 0.177 [0.028, 0.392] & 0.333 [0.097, 0.597] & 17.1\\
o3/N1 & 0.413 [0.182, 0.668] & 0.366 [0.146, 0.616] & 22.0\\
\bottomrule\end{tabularx}\end{table*}
\section{Derived Measurements and Evidence}
\begin{table*}[!t]\caption{Tutor-student, observation, and dossier results on the common field cohort. Tutor and dossier judgments used Opus 5; fitted observation readouts used GPT-5.5. The original Astra and GPT-5.5 observation scores were identified separately from class verdicts. The supplied classifier reference was shown beside the assisted dossier conditions; Astra's three-run reliability was reported in Table V.}
\centering\fontsize{8}{9.5}\selectfont\begin{tabularx}{\textwidth}{@{}>{\hsize=0.9299999999999999\hsize\linewidth=\hsize\raggedright\arraybackslash}X >{\hsize=1.02\hsize\linewidth=\hsize\raggedright\arraybackslash}X >{\hsize=1.0499999999999998\hsize\linewidth=\hsize\raggedright\arraybackslash}X@{}}\toprule
Evidence or output & Field AUC [95\% interval] & Aggregation / assistance\\\midrule
Tutor-student, seed 0 & 0.622 [0.427, 0.792] & Chip mean; classifier-assisted\\
Tutor-student, seed 1 & 0.778 [0.573, 0.938] & Chip mean; classifier-assisted\\
Tutor-student, seed 2 & 0.698 [0.486, 0.885] & Chip mean; classifier-assisted\\
GPT-5.5/N4 class verdict & 0.264 [0.076, 0.493] & All-view mean log odds\\
GPT-5.5/N4 debris observation & 0.745 [0.512, 0.936] & All-view cue mean\\
Astra/N4 debris observation & 0.760 [0.552, 0.931] & All-view cue mean; development-fixed sign\\
Fitted probability readout & 0.498 [0.260, 0.740] & Up to four views; logistic\\
Fitted observation means & 0.521 [0.257, 0.788] & Up to four views; logistic\\
Means and disagreement & 0.521 [0.267, 0.771] & Up to four views; logistic\\
Supplied classifier reference & 0.878 [0.740, 0.976] & Fine-tuned CLIP score\\
Classifier-assisted dossier & 0.889 [0.753, 0.983] & Five judgments; classifier supplied\\
Morphology-only dossier & 0.668 [0.432, 0.885] & Five judgments; numerical morphology\\
Structure-emphasized dossier & 0.788 [0.635, 0.910] & Five judgments; learned-feature summaries\\
\bottomrule\end{tabularx}\end{table*}
The matched numerical block summarized 12 deterministic descriptors: highlight area fraction, major-axis length, minor-axis length, eccentricity, row extent, column extent, detected dark-run length, dark-area fraction, combined highlight/dark-run length, peak intensity, highlight contrast, and highlight-to-background-noise ratio. Contact means and standard deviations were supplied together with development-relative percentiles. Pixel lengths and row/column extents remained image-coordinate quantities. A zero dark-run length denoted the extractor's output when no qualifying run was found.

The measurement-only condition contained these values without an image. The joint condition added exactly the image-only contact sheet. Neither condition supplied classifier predictions or contact identities. Dossier conditions used their original numerical evidence packages: morphology alone, morphology with classifier scores, or structure-emphasized summaries including attribution and retrieval information. The latter two evidence packages were identified separately in Tables II and VI.

The fitted GPT-5.5/N4 probability readout used the logit of the mean class probability. The six-feature readout added means of highlight strength, shadow evidence, geometric consistency, cylindrical regularity, and debris irregularity. The twelve-feature readout further added population standard deviations of the six original fields. These mappings used development-only standardization and logistic fitting. Their 41-contact field evaluation retained 163 chips in total.

\begin{table*}[!t]\caption{All five Astra/N4 observation associations on 41 field contacts. Raw scores were means over all 316 chips. Direction was fixed using one archived selected view from each of 138 development groups: increasing for development AUC at least 0.5, decreasing otherwise. Oriented scores applied that direction unchanged to the field contact means. These scores were not class probabilities and did not replace the N4 class verdict.}
\centering\fontsize{8}{9.5}\selectfont\begin{tabularx}{\textwidth}{@{}>{\hsize=1.12\hsize\linewidth=\hsize\raggedright\arraybackslash}X >{\hsize=0.64\hsize\linewidth=\hsize\raggedright\arraybackslash}X >{\hsize=0.72\hsize\linewidth=\hsize\raggedright\arraybackslash}X >{\hsize=1.52\hsize\linewidth=\hsize\raggedright\arraybackslash}X@{}}\toprule
Astra/N4 observation & Direction & Raw field AUC & Oriented field AUC [95\% interval]\\\midrule
Highlight strength & Increasing & 0.373 & 0.373 [0.132, 0.635]\\
Shadow evidence & Increasing & 0.594 & 0.594 [0.378, 0.795]\\
Geometric consistency & Decreasing & 0.323 & 0.677 [0.462, 0.868]\\
Cylindrical regularity & Decreasing & 0.271 & 0.729 [0.545, 0.892]\\
Debris irregularity & Increasing & 0.760 & 0.760 [0.552, 0.931]\\
\bottomrule\end{tabularx}\end{table*}
In the independent Astra repeat, development-oriented AUCs were 0.420 for highlight strength, 0.561 for shadow evidence, 0.750 for geometric consistency, 0.736 for cylindrical regularity, and 0.750 for debris irregularity. The complete paired estimates were retained in the numerical supplement.

\begin{table*}[!t]\caption{Controlled Astra/N4 follow-up on the same 41 contacts. The original image-only score is shown as a reference. The other three conditions used fresh judgments, with one call per chip and 316 chips per condition. Selected-view identities, class parser, and mean-log-odds pooling were unchanged.}
\centering\fontsize{8}{9.5}\selectfont\begin{tabularx}{\textwidth}{@{}>{\hsize=1.0\hsize\linewidth=\hsize\raggedright\arraybackslash}X >{\hsize=1.12\hsize\linewidth=\hsize\raggedright\arraybackslash}X >{\hsize=1.12\hsize\linewidth=\hsize\raggedright\arraybackslash}X >{\hsize=0.76\hsize\linewidth=\hsize\raggedright\arraybackslash}X@{}}\toprule
Direct configuration & Selected-view AUC [95\% interval] & All-view AUC [95\% interval] & All-view accuracy (\%)\\\midrule
Astra/N4 original & 0.602 [0.424, 0.771] & 0.684 [0.455, 0.889] & 85.4\\
Astra/N4 fresh repeat & 0.608 [0.436, 0.774] & 0.403 [0.212, 0.608] & 56.1\\
N4 measurements only & 0.627 [0.441, 0.804] & 0.632 [0.424, 0.823] & 53.7\\
N4 image + measurements & 0.474 [0.290, 0.660] & 0.417 [0.205, 0.639] & 51.2\\
\bottomrule\end{tabularx}\end{table*}
Categorical labels differed from the prespecified probability-based decisions for 202 original and 194 repeated chips; all reported class scores retained the original probability parser.

\begin{table*}[!t]\caption{Development-trained Astra observation readouts evaluated on 41 field contacts and the same 163 selected chips. Each fitted mapping used the identical 108-group development subset and was applied unchanged to original and repeated field observations. Entries give AUC and 95\% contact-bootstrap intervals; no field-based sign or threshold selection was applied.}
\centering\fontsize{8}{9.5}\selectfont\begin{tabularx}{\textwidth}{@{}>{\hsize=1.02\hsize\linewidth=\hsize\raggedright\arraybackslash}X >{\hsize=0.99\hsize\linewidth=\hsize\raggedright\arraybackslash}X >{\hsize=0.99\hsize\linewidth=\hsize\raggedright\arraybackslash}X@{}}\toprule
Astra readout & Original responses: field AUC & Repeated responses: field AUC\\\midrule
Probability & 0.380 [0.181, 0.590] & 0.668 [0.444, 0.868]\\
Probability and observation means & 0.569 [0.340, 0.785] & 0.670 [0.472, 0.847]\\
Means and disagreement & 0.542 [0.337, 0.736] & 0.701 [0.507, 0.868]\\
\bottomrule\end{tabularx}\end{table*}
\section{Paired Comparisons and Operating Metrics}
\begin{table*}[!t]\caption{Matched-input complementarity. Spearman correlation compares image-only and measurement-only contact scores. AUC differences use paired, class-stratified contact resampling; positive values favor joint input.}
\centering\fontsize{8}{9.5}\selectfont\begin{tabularx}{\textwidth}{@{}>{\hsize=0.64\hsize\linewidth=\hsize\raggedright\arraybackslash}X >{\hsize=1.12\hsize\linewidth=\hsize\raggedright\arraybackslash}X >{\hsize=1.12\hsize\linewidth=\hsize\raggedright\arraybackslash}X >{\hsize=1.12\hsize\linewidth=\hsize\raggedright\arraybackslash}X@{}}\toprule
Model & Image/measurement rho & Joint - images [95\% interval] & Joint - measurements [95\% interval]\\\midrule
o3 & 0.190 & -0.068 [-0.288, +0.139] & -0.095 [-0.255, +0.049]\\
GPT-5.5 & 0.401 & +0.108 [-0.061, +0.281] & +0.005 [-0.177, +0.188]\\
GPT-5.2 & 0.194 & +0.123 [-0.083, +0.335] & +0.019 [-0.177, +0.184]\\
Astra & 0.405 & +0.061 [-0.069, +0.186] & -0.151 [-0.325, +0.016]\\
GPT-5.6 Sol & 0.332 & -0.014 [-0.259, +0.253] & -0.111 [-0.300, +0.056]\\
\bottomrule\end{tabularx}\end{table*}
The adjusted one-sided view-budget criterion used the original family of tested budgets. Five of six looks satisfied the illustrative 0.05 AUC-loss tolerance. For six of eight, the mean loss was 0.030 and the adjusted upper bound was 0.053. Pointwise two-sided intervals for the same comparisons were reported in Table IV. Each look-count curve retained the same contacts at all of its budgets.

For Astra/N4, the paired all-view minus selected-view AUC difference was +0.082, with a 95\% contact-bootstrap interval of [-0.135, +0.300]. This comparison used the same 41 contacts and the fixed selected view, rather than averaging over possible view allocations.

\begin{table*}[!t]\caption{Fixed-threshold classification by standardized frozen CLIP and Astra/N4. TP, FN, TN, and FP denote positive contacts recovered, positive contacts missed, clutter correctly rejected, and clutter flagged, respectively. The selected CLIP threshold maximized balanced accuracy on development OOF predictions; Astra used its original default.}
\centering\fontsize{8}{9.5}\selectfont\begin{tabularx}{\textwidth}{@{}>{\hsize=1.56\hsize\linewidth=\hsize\raggedright\arraybackslash}X >{\hsize=0.78\hsize\linewidth=\hsize\raggedright\arraybackslash}X >{\hsize=0.78\hsize\linewidth=\hsize\raggedright\arraybackslash}X >{\hsize=0.96\hsize\linewidth=\hsize\raggedright\arraybackslash}X >{\hsize=0.96\hsize\linewidth=\hsize\raggedright\arraybackslash}X >{\hsize=0.96\hsize\linewidth=\hsize\raggedright\arraybackslash}X@{}}\toprule
Classifier / threshold & TP / FN & TN / FP & Sensitivity (\%) & Specificity (\%) & Balanced accuracy (\%)\\\midrule
CLIP: default 0.5000 & 32 / 0 & 1 / 8 & 100.0 & 11.1 & 55.6\\
CLIP: selected 0.6283 & 31 / 1 & 2 / 7 & 96.9 & 22.2 & 59.5\\
Astra/N4: log odds 0 & 31 / 1 & 4 / 5 & 96.9 & 44.4 & 70.7\\
\bottomrule\end{tabularx}\end{table*}
These decisions and the dig rankings were calculated from the same saved scores for each method. Dig operating points used score ordering and contact budgets, while the fixed-threshold metrics applied the specified classification boundary to all 41 contacts.

\begin{table*}[!t]\caption{Fresh replication of previously evaluated requests. Agreement used chip probabilities at threshold 0.5, and rho was the Spearman correlation of chip scores. Field AUCs used all-view mean log odds on 41 contacts; development controls used 24 contacts per model and were evaluated for repeatability rather than benchmark AUC.}
\centering\fontsize{8}{9.5}\selectfont\begin{tabularx}{\textwidth}{@{}>{\hsize=1.7000000000000002\hsize\linewidth=\hsize\raggedright\arraybackslash}X >{\hsize=0.5\hsize\linewidth=\hsize\raggedright\arraybackslash}X >{\hsize=0.8500000000000001\hsize\linewidth=\hsize\raggedright\arraybackslash}X >{\hsize=0.65\hsize\linewidth=\hsize\raggedright\arraybackslash}X >{\hsize=1.3\hsize\linewidth=\hsize\raggedright\arraybackslash}X@{}}\toprule
Replication control & Chip pairs & Chip agreement (\%) & Chip rank rho & All-view AUC: original / repeat\\\midrule
Fable 5.1/N1 (development) & 24 & 95.8 & 0.944 & Not reported\\
Opus 5/N1 (development) & 24 & 100.0 & 0.943 & Not reported\\
Gemini 3.7 Flash/N1 (development) & 24 & 95.8 & 0.789 & Not reported\\
GPT-5.5/N1 (development) & 24 & 75.0 & 0.892 & Not reported\\
Astra/N1 (development) & 24 & 45.8 & -0.182 & Not reported\\
Grok 4.20 Reasoning/N1 (development) & 24 & 91.7 & 0.677 & Not reported\\
GPT-5.5/N4 (field) & 316 & 93.0 & 0.581 & 0.264 / 0.233\\
Astra/N2 (field) & 316 & 96.2 & 0.809 & 0.413 / 0.382\\
\bottomrule\end{tabularx}\end{table*}
All 776 replication judgments were valid. For the two field controls, contact-level class decisions agreed completely after all-view pooling. Their paired AUC changes were both -0.031, with 95\% intervals of [-0.167, +0.076] for GPT-5.5/N4 and [-0.135, +0.063] for Astra/N2. The separate GPT-5.5 debris-observation AUC changed from 0.745 to 0.701. None of these repeated scores replaced or was averaged into a primary benchmark estimate.

\begin{table*}[!t]\caption{Original frozen-CLIP and direct-Astra dig-list comparison. Each UXO/clutter pair counts the positive and negative contacts in the selected prefix. These are the unchanged original rankings, retained separately from the three-run comparison in Table VII.}
\centering\fontsize{8}{9.5}\selectfont\begin{tabularx}{\textwidth}{@{}>{\hsize=0.8999999999999999\hsize\linewidth=\hsize\raggedright\arraybackslash}X >{\hsize=1.1500000000000001\hsize\linewidth=\hsize\raggedright\arraybackslash}X >{\hsize=0.8999999999999999\hsize\linewidth=\hsize\raggedright\arraybackslash}X >{\hsize=1.1500000000000001\hsize\linewidth=\hsize\raggedright\arraybackslash}X >{\hsize=0.8999999999999999\hsize\linewidth=\hsize\raggedright\arraybackslash}X@{}}\toprule
Investigation budget & CLIP: UXO / clutter & CLIP recall (\%) & Astra: UXO / clutter & Astra recall (\%)\\\midrule
15 & 15 / 0 & 46.9 & 13 / 2 & 40.6\\
28 & 27 / 1 & 84.4 & 23 / 5 & 71.9\\
30 & 28 / 2 & 87.5 & 25 / 5 & 78.1\\
32 & 29 / 3 & 90.6 & 27 / 5 & 84.4\\
39 & 32 / 7 & 100.0 & 32 / 7 & 100.0\\
41 & 32 / 9 & 100.0 & 32 / 9 & 100.0\\
\bottomrule\end{tabularx}\end{table*}
\begin{table*}[!t]\caption{Pairwise Spearman correlations of Astra/N4 contact scores across three unchanged image-only runs. Each correlation used all 41 contacts, with average ranks for exact ties. Run numbers match Table V.}
\centering\fontsize{8}{9.5}\selectfont\begin{tabularx}{\textwidth}{@{}>{\hsize=1.36\hsize\linewidth=\hsize\raggedright\arraybackslash}X >{\hsize=0.88\hsize\linewidth=\hsize\raggedright\arraybackslash}X >{\hsize=0.88\hsize\linewidth=\hsize\raggedright\arraybackslash}X >{\hsize=0.88\hsize\linewidth=\hsize\raggedright\arraybackslash}X@{}}\toprule
Astra ranking score & Run 1 vs 2 & Run 1 vs 3 & Run 2 vs 3\\\midrule
Astra direct & -0.083 & -0.134 & 0.293\\
Astra debris & 0.883 & 0.903 & 0.864\\
\bottomrule\end{tabularx}\end{table*}
\end{document}